\documentclass[letterpaper]{article} 
\usepackage{aaai2027}  
\usepackage[hyphens]{url}  
\usepackage{graphicx} 
\usepackage{natbib}  
\usepackage{caption} 
\usepackage{algorithm}
\usepackage{algorithmic}

\usepackage{newfloat}
\usepackage{listings}
\DeclareCaptionStyle{ruled}{labelfont=normalfont,labelsep=colon,strut=off} 
\floatstyle{ruled}
\newfloat{listing}{tb}{lst}{}
\floatname{listing}{Listing}

\usepackage{booktabs}

\usepackage{amsmath}
\usepackage{amssymb}
\usepackage{multirow}

\title{RACE: Reliability-Aware Clinical Evidence Collaboration for Longitudinal Radiology Report Generation}
\author {
    Qingqing Gao\textsuperscript{\rm 1},
    Yijian Fan\textsuperscript{\rm 2},
    Tengfei Liu\textsuperscript{\rm 1}\thanks{Corresponding author},
    Boyue Wang\textsuperscript{\rm 1},
    Zhongfan Sun\textsuperscript{\rm 3},
    Yongli Hu\textsuperscript{\rm 1},\\
    Xiaojun Chang\textsuperscript{\rm 4},
    Zhaohui Liu\textsuperscript{\rm 5}\footnotemark[1]
}
\affiliations {
    \textsuperscript{\rm 1}School of Information Science and Technology, Beijing University of Technology, Beijing, China\\
    \textsuperscript{\rm 2}Australian Artificial Intelligence Institute, University of Technology Sydney, Sydney, Australia\\
    \textsuperscript{\rm 3}Institute of Computing Technology, Chinese Academy of Sciences, Beijing, China\\
    \textsuperscript{\rm 4}School of Information Science and Technology, University of Science and Technology of China, Hefei, China\\
    \textsuperscript{\rm 5}Department of Radiology, Beijing Ditan Hospital, Capital Medical University, Beijing, China\\
    gaoqq@emails.bjut.edu.cn, yijian.fan@student.uts.edu.au, \{tfliu, wby, huyongli\}@bjut.edu.cn, sunzhongfan@ict.ac.cn, cxj273@gmail.com, lzhtrhos@163.com
}

\begin{document}

\maketitle

\begin{abstract}
Radiology report generation (RRG) aims to produce clinically accurate diagnostic descriptions from medical images. In longitudinal RRG, a key challenge is not only to model current abnormalities and their temporal evolution, but also to reliably transfer multimodal clinical evidence to a large language model (LLM). Existing methods mainly focus on longitudinal evidence extraction and fusion, while overlooking the heterogeneous reliability of disease-specific evidence. Moreover, discrete disease predictions used for explicit clinical guidance may compress fine-grained pathological and temporal information and propagate uncertain predictions into unsupported statements. To address these limitations, we propose \textbf{RACE}, a reliability-aware representation-level interface for longitudinal RRG. RACE extracts complementary disease-state and disease-progression evidence, independently estimates the predictive reliability of the two evidence streams, and constructs a structured clinical prefix that attenuates low-reliability content while preserving fine-grained clinical semantics. A reliability-weighted evidence–report consistency objective further aligns report-side semantics with trustworthy evidence, providing complementary control over evidence injection and semantic preservation. Experiments demonstrate that RACE achieves superior clinical efficacy while maintaining competitive language generation performance.

\end{abstract}


\section{Introduction}
\label{sec:introduction}

Radiology report generation (RRG) aims to automatically translate medical images into clinically meaningful diagnostic narratives. Most existing  methods~\cite{li2023dynamic,tanida2023interactive,wang2023metransformer,jin2024promptmrg,shen2024automatic,liu2024bootstrapping,huang2025damper,xiao2025radiology} generate reports primarily from the current examination by learning mappings between visual findings and textual descriptions. However, in routine clinical practice, radiologists commonly compare the current examination with prior clinical history to determine not only which abnormalities are currently present, but also how they have evolved over time, which motivates longitudinal RRG~\cite{serra2023controllable,zhu2023utilizing,liu2024hc,wang2024hergen,liu2026priorrg,gao2026mare}.

\begin{figure}[t!]
  \centering
  \includegraphics[width=1\linewidth]{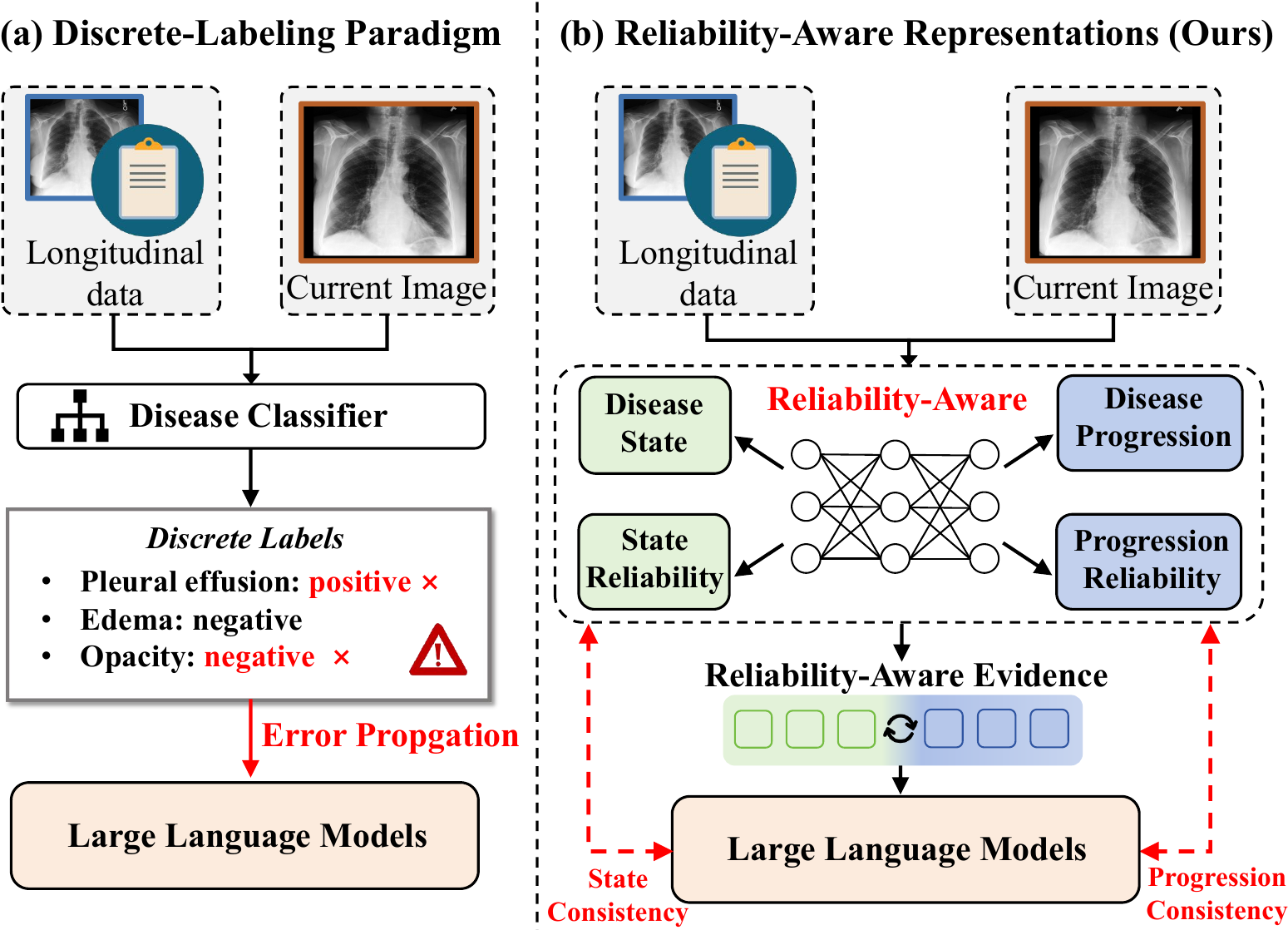}
  \caption{Comparison between discrete label prompting and our reliability-aware representation-level collaboration. RACE preserves disease-specific state and progression evidence and controls their contributions according to predictive reliability, reducing error propagation to the LLM.}\label{fig:motivation}
\end{figure}

Recent advances in large language models (LLMs) have substantially strengthened the language-generation capabilities of RRG systems, enabling increasingly coherent, detailed, and radiologist-like reports~\cite{wang2023r2gengpt,liu2024bootstrapping,wang2025llm}. Nevertheless, the clinical value of a generated report is determined not merely by its fluency, but by whether its statements are faithfully supported by the available clinical evidence. A report may appear plausible and professionally written while still omitting important abnormalities, introducing unsupported findings, or incorrectly describing disease changes~\cite{ostmeier2024green,wang2025semantic}. Existing longitudinal methods have substantially advanced historical evidence modeling through multimodal interaction, temporal representation learning, cross-examination alignment, and explicit disease-evolution reasoning~\cite{serra2023controllable,zhu2023utilizing,liu2024hc,zhang2025libra,liu2026priorrg,gao2026mare}. However, they mainly focus on evidence extraction and fusion, while how the resulting multimodal evidence should be reliably transferred to an LLM remains underexplored.  Some representative methods~\cite{jin2024promptmrg,chen2025diallama} provide explicit clinical guidance by converting auxiliary disease predictions into token-level or textual prompts. Although this classification-then-generation paradigm improves clinical efficacy, it establishes a hard diagnostic interface between visual perception and language generation.

As illustrated in Fig.~\ref{fig:motivation}(a), sparse categorical predictions compress the richer disease-specific representations from which they are derived, discarding fine-grained pathological and temporal cues while obscuring predictive uncertainty. Once an ambiguous or erroneous prediction is encoded as a fixed diagnostic prompt, the LLM may elaborate the incorrect premise into a fluent but clinically unsupported statement. Conversely, directly transferring or fusing latent representations preserves more clinical detail but may indiscriminately inject uncertain information into the LLM.

The challenge becomes more pronounced in longitudinal RRG. Multimodal longitudinal evidence naturally contains two semantically distinct yet complementary components: \emph{disease-state evidence}, which characterizes the current clinical status, and \emph{disease-progression evidence}, which describes its temporal evolution. Their reliability is both disease-dependent and asymmetric: a disease may be clearly identified in the current examination while its temporal change remains ambiguous, or vice versa. A reliable clinical interface should therefore preserve fine-grained state and progression representations while independently regulating the contribution of each disease and evidence type according to its predictive reliability.

To this end, we propose \textbf{Reliability-Aware Clinical Evidence Collaboration (RACE)}, which recasts clinical guidance from discrete label prompting to reliability-aware representation-level evidence collaboration, as illustrated in Fig.~\ref{fig:motivation}(b). RACE decomposes clinical evidence into two complementary streams of disease-specific state and progression representations, thereby retaining the fine-grained clinical cues hidden behind categorical predictions. It further estimates disease-wise reliability from predictive certainty and constructs a structured, reliability-conditioned clinical prefix, suppressing the influence of less reliable content while preserving disease identity and evidence-type semantics. Beyond input-side evidence calibration, RACE introduces a reliability-weighted evidence-report consistency objective that anchors the generated report semantics to trustworthy multimodal clinical evidence. This dual-sided reliability control---regulating both evidence injection and semantic preservation---forms a robust clinical interface between longitudinal perception and LLM generation.

We summarize our main contributions as follows:
\begin{itemize}
    \item We propose RACE, which replaces discrete diagnostic prompts with fine-grained disease-state and disease-progression representations, enabling the LLM to directly exploit structured longitudinal clinical evidence.

    \item We introduce dual-sided reliability control that calibrates evidence injection through a reliability-conditioned clinical prefix and preserves trustworthy clinical semantics through reliability-weighted evidence-report consistency.

    \item Extensive experiments on Longitudinal-MIMIC demonstrate that RACE consistently improves the clinical fidelity of longitudinal radiology report generation.
\end{itemize}

\section{Related Work}
\label{sec:related_work}

\subsection{Radiology Report Generation}

Radiology report generation has evolved from conventional encoder--decoder architectures toward models with stronger clinical guidance. Existing methods improve image--text correspondence through memory mechanisms, semantic alignment, disease knowledge, and anatomical cues~\cite{chen2020generating,chen2022cross,li2023dynamic,tanida2023interactive,shen2024automatic,huang2025damper}. More recently, LLM-based approaches enhance report fluency and clinical reasoning by aligning visual features with pretrained language models or adapting LLMs to radiology data~\cite{wang2023r2gengpt,liu2024bootstrapping,wang2025llm}. Among them, PromptMRG converts auxiliary disease predictions into diagnosis-driven token prompts~\cite{jin2024promptmrg}, while Dia-LLaMA expresses predicted disease states as textual guidance for an LLM~\cite{chen2025diallama}. Although such classification-guided methods provide explicit clinical conditions, discrete predictions may discard fine-grained pathological information and conceal predictive uncertainty. RACE instead transfers continuous disease-specific evidence and controls its contribution according to reliability.

\subsection{Longitudinal Radiology Report Generation}

Longitudinal RRG incorporates historical examinations to identify both current abnormalities and their temporal evolution. Existing methods learn longitudinal representations by combining current images with prior images or reports~\cite{serra2023controllable,zhu2023utilizing}. RECAP explicitly predicts clinical observations and disease progressions before report generation~\cite{hou2023recap}, whereas HERGen integrates multiple visits through causal temporal interaction~\cite{wang2024hergen}. HC-LLM further learns time-shared and time-specific representations under cross-time and cross-modal constraints~\cite{liu2024hc}. Recent studies strengthen longitudinal reasoning through prior-guided representation learning and decoding~\cite{liu2026priorrg}, or model disease evolution as multimodal analogical reasoning~\cite{gao2026mare}.
Existing longitudinal methods mainly improve evidence extraction and fusion, while paying less attention to its reliable transfer to the LLM. RACE addresses this gap through a reliability-conditioned representation-level interface that preserves disease-specific evidence and anchors generation to trustworthy clinical semantics.

\section{Method}
\label{sec:method}

\subsection{Problem Formulation and Overview}
\label{sec:method_overview}

Given a longitudinal radiology dataset $\mathcal{D}$, each training sample consists of a current image $\mathbf{I}_{t}$, a previous image $\mathbf{I}_{t-1}$, the corresponding previous report $\mathbf{R}_{t-1}$, and the target current report $\mathbf{R}_{t}$. Longitudinal radiology report generation aims to learn a conditional generation model:
\begin{equation}
    \hat{\mathbf{R}}_{t}
    =
    \mathcal{F}_{\mathrm{RACE}}
    \left(
    \mathbf{I}_{t},
    \mathbf{I}_{t-1},
    \mathbf{R}_{t-1}
    \right),
\end{equation}
which produces a clinically accurate description of both the current findings and their temporal evolution.

\begin{figure*}[t!]
  \centering  \includegraphics[width=0.95\linewidth]{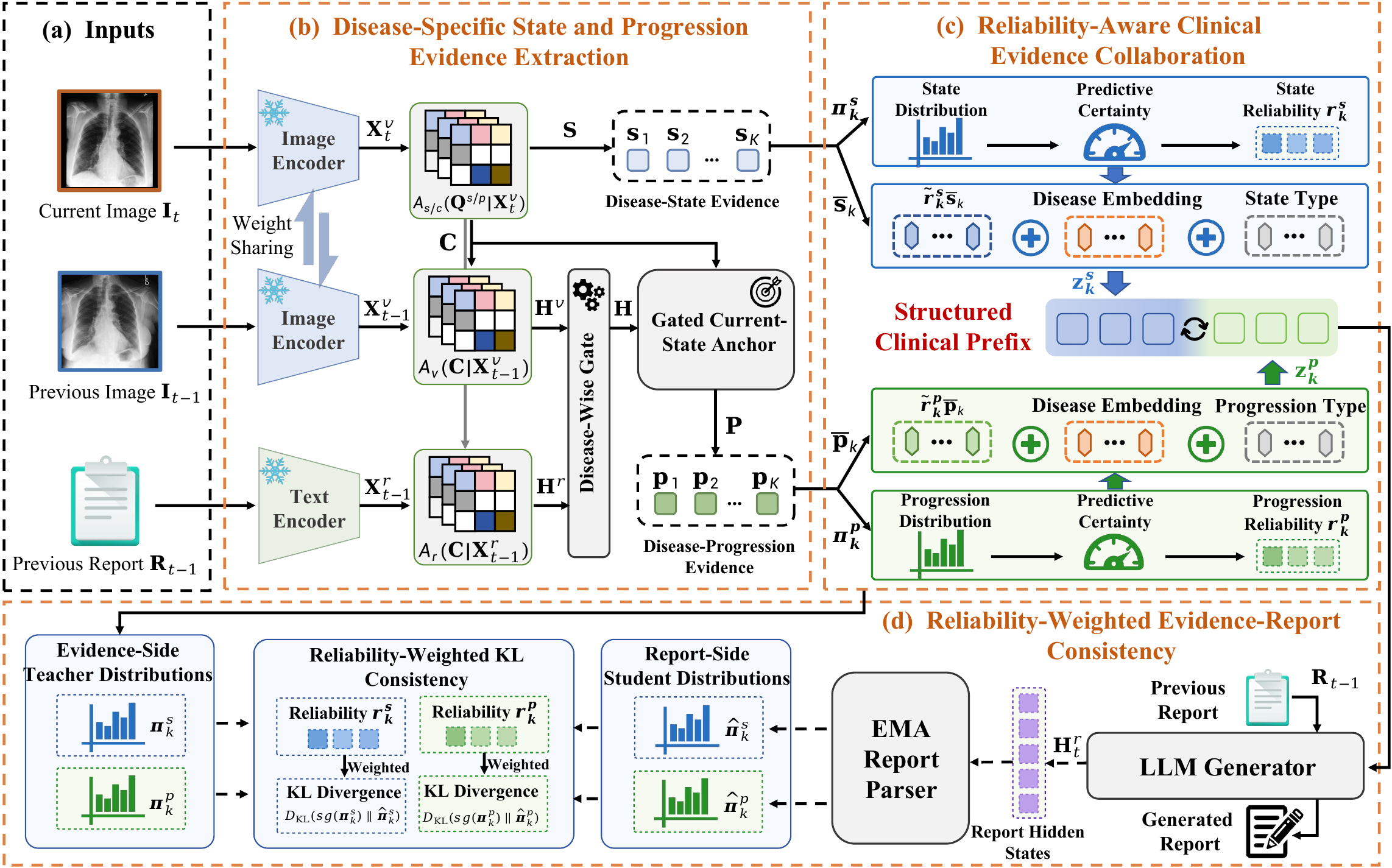}
  \caption{Overview of RACE. RACE extracts disease-specific state and progression evidence from current and historical multimodal inputs, estimates their predictive reliabilities, and constructs a structured clinical prefix for current-report generation. During training, reliability-weighted evidence–report consistency aligns report semantics with trustworthy clinical evidence.}
  \label{fig:framework}
\end{figure*}

Let $\mathcal{C}=\{c_k\}_{k=1}^{K}$ denote a predefined set of $K$ disease concepts. Rather than compressing longitudinal observations into discrete diagnostic prompts, RACE represents each disease using two complementary continuous evidence streams. Specifically, the disease-state evidence $\mathbf{s}_{k}\in\mathbb{R}^{d}$ characterizes the current clinical status of disease $c_k$, while the disease-progression evidence $\mathbf{p}_{k}\in\mathbb{R}^{d}$ characterizes its change relative to the previous examination. We collect them as:
\begin{equation}
    \mathbf{S}
    =
    [\mathbf{s}_{1},\ldots,\mathbf{s}_{K}]^{\top},
    \qquad
    \mathbf{P}
    =
    [\mathbf{p}_{1},\ldots,\mathbf{p}_{K}]^{\top},
\end{equation}
where $\mathbf{S},\mathbf{P}\in\mathbb{R}^{K\times d}$. As illustrated in Fig.~\ref{fig:framework}, RACE first encodes the current image, previous image, and previous report into multimodal longitudinal features. Disease-specific queries then extract state evidence from the current examination and progression evidence through disease-aligned comparison with historical visual and textual information. For each disease and evidence type, RACE estimates a scalar predictive reliability and uses it to regulate the corresponding clinical content. The reliability-conditioned evidence is further combined with disease-identity and evidence-type embeddings to construct a structured clinical prefix, which guides the LLM to generate the current report.

During training, auxiliary classifiers provide semantic supervision for the state and progression evidence. In addition, a report-side clinical parser maps report hidden representations back to structured disease distributions, enabling a reliability-weighted evidence-report consistency objective. This objective constrains the generated semantics more strongly when the underlying clinical evidence is reliable. The report parser and consistency branch are used only during training and introduce no additional inference-time inputs.

\subsection{Disease-Specific State and Progression Evidence Extraction}
\label{sec:evidence_extraction}

We first encode the current image, previous image, and previous report into token-level representations:
\begin{equation}
    \mathbf{X}_{t}^{v}
    =
    \mathcal{E}_{v}(\mathbf{I}_{t}),
    \quad
    \mathbf{X}_{t-1}^{v}
    =
    \mathcal{E}_{v}(\mathbf{I}_{t-1}),
    \quad
    \mathbf{X}_{t-1}^{r}
    =
    \mathcal{E}_{r}(\mathbf{R}_{t-1}),
\end{equation}
where $\mathcal{E}_{v}$ denotes the shared visual encoder and
$\mathcal{E}_{r}$ denotes the report encoder. Let
$\mathbf{Q}^{s},\mathbf{Q}^{p}\in\mathbb{R}^{K\times d}$
denote two sets of learnable disease queries for state and
progression modeling, respectively. Both query sets are
initialized from the same disease-concept embeddings and
subsequently optimized as separate learnable parameters.

\noindent \textbf{Disease-state evidence.}
To preserve disease-specific clinical information beyond categorical predictions, the disease queries attend to the current-image tokens through a cross-attention operator $\mathcal{A}$:
\begin{equation}
    \mathbf{S}
    =
    \mathcal{A}_{s}
    \left(
        \mathbf{Q}^{s},
        \mathbf{X}_{t}^{v},
        \mathbf{X}_{t}^{v}
    \right)
    =
    [\mathbf{s}_{1},\ldots,\mathbf{s}_{K}]^{\top},
\end{equation}
Each vector $\mathbf{s}_{k}$ summarizes the current visual evidence associated with disease $c_k$. An auxiliary classifier $\mathcal{C}_{s}$ maps $\mathbf{S}$ to disease-state predictions over $\mathcal{Y}_{s}=\{\textit{not mentioned},\textit{positive},\textit{negative},\textit{uncertain}\}$, providing explicit semantic supervision during training. Importantly, these discrete predictions are not passed to the LLM; instead, the continuous evidence vectors $\mathbf{S}$ form the clinical interface for report generation.

\begin{table*}[h]\small
\centering
\setlength\tabcolsep{4.5pt} 
\renewcommand{\arraystretch}{0.9}
\begin{tabular}{l|c|c|cccccc|ccc}
\toprule
 \multirow{2}{*}{\textbf{Model}} & \multirow{2}{*}{\textbf{Year}} & \multirow{2}{*}{\textbf{Inputs}} & \multicolumn{6}{c|}{\textbf{NLG metrics}} & \multicolumn{3}{c}{\textbf{CE metrics}}\\ 
 & & & BLEU-1 & BLEU-2 & BLEU-3 & BLEU-4 & METEOR & ROUGE-L & PREC & REC & F-1\\
\midrule
Transformer & 2017 & Single & 0.294 & 0.178 & 0.119 & 0.085 & 0.123 & 0.256 &-& -& -\\
 AoANet & 2019 & Single & 0.272 & 0.168 & 0.112 & 0.080 & 0.115 & 0.249& -& -& -\\
 CNN+Trans & 2019 & Single & 0.299 & 0.186 & 0.124 & 0.088 & 0.120 & 0.263& -& -& -\\
 R2Gen & 2020 & Single & 0.302 & 0.183 & 0.122 & 0.087 & 0.124 & 0.259& -& -& -\\
 R2CMN & 2021 & Single & 0.305 & 0.184 & 0.122 & 0.085 & 0.126 & 0.265& -& -& -\\
 CvT2DistilGPT2 & 2023 & Single & 0.365 & 0.226 & 0.151 & 0.107 & 0.143 & 0.275& 0.367& 0.258& 0.261\\
 R2GenGPT& 2023& Single & 0.365 & 0.230 & 0.156 & 0.111 & 0.139 & 0.271 & 0.297 & 0.240 & 0.247 \\
PromptMRG& 2024& Single& 0.370 & 0.219 & 0.141 & 0.098 & 0.144& 0.266 & - & - & -\\
 \midrule
 Prefilling & 2023 & Longitudinal & 0.343 & 0.210 & 0.140 & 0.099 & 0.137 & 0.271& -& -&-\\
 HERGen & 2024 & Longitudinal & 0.389 & 0.242 & 0.163 & 0.117 & 0.155 & 0.282& 0.421 & 0.289 &0.295\\
 HC-LLM& 2025& Longitudinal & 0.404& 0.260& 0.178& 0.128& 0.160& 0.287& 0.417& 0.357&0.357\\
 MARE& 2026& Longitudinal & \textbf{0.409} & \textbf{0.265} & \textbf{0.184} & \textbf{0.133} & \textbf{0.161} & \textbf{0.291} & 0.433 & 0.378 &0.375 \\
 BiOTPrompt& 2026& Longitudinal & 0.397& 0.253 & 0.174& 0.126& 0.155& 0.285& 0.471& 0.424&0.417\\
 \textbf{RACE (Ours)}& - & Longitudinal & 0.402&0.255 &0.172&0.123&0.160&0.285&\textbf{0.480}&\textbf{0.445}&\textbf{0.431}\\
\bottomrule
\end{tabular}
\caption{Performance comparison with state-of-the-art methods on the Longitudinal-MIMIC dataset.}
\label{sota}
\end{table*}

\noindent \textbf{Disease-progression evidence.}
Progression modeling requires disease-aligned comparison rather than global subtraction between examinations.
We first retrieve current disease representations using a progression-specific cross-attention operator:
\begin{equation}
    \mathbf{C}
    =
    \mathcal{A}_{c}
    \left(
        \mathbf{Q}^{p},
        \mathbf{X}_{t}^{v},
        \mathbf{X}_{t}^{v}
    \right).
\end{equation}

The resulting representations then query the previous image and report through two independently parameterized cross-attention operators:
\begin{equation}
    \mathbf{H}^{v}
    =
    \mathcal{A}_{v}
    \left(
        \mathbf{C},
        \mathbf{X}_{t-1}^{v},
        \mathbf{X}_{t-1}^{v}
    \right),
    \quad
    \mathbf{H}^{r}
    =
    \mathcal{A}_{r}
    \left(
        \mathbf{C},
        \mathbf{X}_{t-1}^{r},
        \mathbf{X}_{t-1}^{r}
    \right).
\end{equation}

The previous image provides direct visual evidence of temporal changes, while the previous report supplies complementary semantic evidence about historically documented findings. We integrate them using a disease-wise gate:
\begin{equation}
    \mathbf{G}^{h}
    =
    \sigma\!\left(
        \mathcal{G}_{h}
        \left(
            [\mathbf{H}^{v};\mathbf{H}^{r}]
        \right)
    \right),
    \quad
    \mathbf{H}
    =
    \operatorname{LN}
    \left(
        \mathbf{H}^{v}
        +
        \mathbf{G}^{h}\odot\mathbf{H}^{r}
    \right),
\end{equation}
where $\mathcal{G}$ denotes a two-layer multilayer perceptron, $\sigma$ denotes the sigmoid function.
To characterize temporal changes, the aligned historical evidence is contrasted with the current disease representations in a shared comparison space. Since a pure difference may obscure the current disease status required for report generation, we further introduce a gated current-state anchor:
\begin{equation}
    \begin{gathered}
        \mathbf{D}
        =
        \operatorname{LN}
        \left(
            \mathcal{P}_{c}(\mathbf{C})
            -
            \mathcal{P}_{h}(\mathbf{H})
        \right),
        \\[2pt]
        \mathbf{G}^{a}
        =
        \sigma\!\left(
            \mathcal{G}_{a}
            \left(
                [\mathbf{C};\mathbf{D}]
            \right)
        \right),
        \\[2pt]
        \mathbf{P}
        =
        \mathcal{F}_{p}
        \left(
            \operatorname{LN}
            \left(
                \mathbf{D}
                +
                \mathbf{G}^{a}\odot
                \mathcal{P}_{a}(\mathbf{C})
            \right)
        \right),
    \end{gathered}
\end{equation}
where $\mathcal{P}$ denotes a linear projection layer, $\mathcal{F}_{p}$ denotes a two-layer feed-forward network, and $\mathbf{P}=[\mathbf{p}_{1},\ldots,\mathbf{p}_{K}]^{\top}$ denotes the disease-progression evidence.
An auxiliary classifier $\mathcal{C}_{p}$ maps $\mathbf{P}$ to disease-progression predictions over $\mathcal{Y}_{p}=\{\textit{stable},\textit{improved},\textit{worsened},\textit{new},\textit{resolved}\}$, providing explicit temporal supervision during training. We derive these progression labels from consecutive disease-state transitions and explicit temporal expressions in the current report.\footnote{Detailed progression-label construction rules, including validity masking and conflict resolution, are provided in the extended version.} Ambiguous or conflicting cases are excluded from progression supervision using a validity mask. This design preserves both temporal variation and the current clinical endpoint, yielding disease-specific progression representations suitable for downstream evidence collaboration.

\subsection{Reliability-Conditioned Clinical Prefix}
\label{sec:evidence_collaboration}

\noindent \textbf{Disease-wise reliability estimation.}
State and progression evidence may differ substantially in predictive reliability across diseases. We therefore estimate their reliability independently rather than treating all evidence as equally trustworthy. Let
\begin{equation}
\label{eq:evidence_distributions}
    \boldsymbol{\pi}_{k}^{s}
    =
    \operatorname{softmax}
    \left(
        \mathcal{C}_{s}(\mathbf{s}_{k})
    \right),
    \quad
    \boldsymbol{\pi}_{k}^{p}
    =
    \operatorname{softmax}
    \left(
        \mathcal{C}_{p}(\mathbf{p}_{k})
    \right),
\end{equation}
denote the predictive distributions of disease $c_k$ over the state and progression categories, respectively. Their reliability scores are derived from normalized predictive entropy:
\begin{equation}
    r_{k}^{q}
    =
    1-
    \frac{
        \mathcal{H}\!\left(\boldsymbol{\pi}_{k}^{q}\right)
    }{
        \log C_{q}
    },
    \qquad
    q\in\{s,p\},
\end{equation}
where $\mathcal{H}$ denotes entropy, while $C_s=|\mathbb{Y}_{s}|$ and $C_p=|\mathbb{Y}_{p}|$. Predictive entropy serves as a practical proxy for evidence reliability rather than a calibrated probability of correctness. A concentrated predictive distribution yields high reliability, whereas an ambiguous distribution is assigned a lower score. This formulation provides disease- and evidence-type-specific control, allowing state evidence to remain influential even when the corresponding progression evidence is uncertain, and vice versa.

\noindent \textbf{Structured clinical prefix construction.}
We next project the two evidence streams into the LLM hidden space:
\begin{equation}
    \bar{\mathbf{s}}_{k}
    =
    \mathcal{P}_{s}(\mathbf{s}_{k}),
    \qquad
    \bar{\mathbf{p}}_{k}
    =
    \mathcal{P}_{p}(\mathbf{p}_{k}).
\end{equation}

To attenuate unreliable content without completely discarding potentially useful evidence, we use an effective reliability
$\tilde{r}_{k}^{q}=\rho+(1-\rho)r_{k}^{q}$, where $\rho$ is a small reliability floor. The structured state and progression tokens are then constructed as:
\begin{equation}
    \begin{aligned}
        \mathbf{z}_{k}^{s}
        &=
        \operatorname{LN}
        \left(
            \tilde{r}_{k}^{s}\bar{\mathbf{s}}_{k}
            +
            \mathbf{d}_{k}
            +
            \mathbf{t}^{s}
        \right),\\
        \mathbf{z}_{k}^{p}
        &=
        \operatorname{LN}
        \left(
            \tilde{r}_{k}^{p}\bar{\mathbf{p}}_{k}
            +
            \mathbf{d}_{k}
            +
            \mathbf{t}^{p}
        \right),
    \end{aligned}
\end{equation}
where $\mathbf{d}_{k}$ is the embedding of disease $c_k$, $\mathbf{t}^{s}$ and $\mathbf{t}^{p}$ distinguish the two evidence types. Reliability therefore modulates only the clinical content, while disease identity and evidence-type semantics remain intact.

Finally, all disease-specific tokens are concatenated to form the structured clinical prefix:
\begin{equation}
    \mathbf{Z}
    =
    [
        \mathbf{z}_{1}^{s},\ldots,\mathbf{z}_{K}^{s};
        \mathbf{z}_{1}^{p},\ldots,\mathbf{z}_{K}^{p}
    ],
\end{equation}
which enables the LLM to jointly exploit complementary state and progression evidence. Unlike discrete diagnostic prompts, $\mathbf{Z}$ preserves fine-grained clinical representations while explicitly suppressing the influence of ambiguous evidence.

\subsection{Reliability-Weighted Evidence-Report Consistency}
\label{sec:report_consistency}

Reliability-conditioned evidence injection does not explicitly guarantee that the LLM preserves trustworthy clinical semantics during generation. We therefore introduce a reliability-weighted evidence-report consistency objective that aligns report-side clinical distributions with the predictive distributions derived from disease-state and disease-progression evidence.

During training, let $\mathbf{H}_{t}^{r}\in\mathbb{R}^{L\times d_{\ell}}$ denote the LLM hidden representations corresponding to the target current-report tokens. A report parser $\mathcal{P}_{r}$ uses disease-specific queries to recover structured clinical distributions from $\mathbf{H}_{t}^{r}$. To avoid trivial co-adaptation between the parser and generator, consistency is evaluated using its frozen exponential-moving-average (EMA) copy $\overline{\mathcal{P}}_{r}$:
\begin{equation}
    \left\{
    \hat{\boldsymbol{\pi}}_{k}^{s},
    \hat{\boldsymbol{\pi}}_{k}^{p}
    \right\}_{k=1}^{K}
    =
    \overline{\mathcal{P}}_{r}
    \left(
        \mathbf{H}_{t}^{r}
    \right),
\end{equation}
where $\hat{\boldsymbol{\pi}}_{k}^{s}$ and $\hat{\boldsymbol{\pi}}_{k}^{p}$ are the report-side state and progression distributions for disease $c_k$.

The evidence-side distributions $\boldsymbol{\pi}_{k}^{s}$ and $\boldsymbol{\pi}_{k}^{p}$ defined in Eq.~\eqref{eq:evidence_distributions} serve as semantic targets. For evidence type $q\in\{s,p\}$, we define
\begin{equation}
    \mathcal{L}_{\mathrm{con}}^{q}
    =
    \frac{
        \sum_{k=1}^{K}
        m_{k}^{q}
        \operatorname{sg}(r_{k}^{q})
        D_{\mathrm{KL}}
        \left(
            \operatorname{sg}
            \left(
                \boldsymbol{\pi}_{k}^{q}
            \right)
            \,\Vert\,
            \hat{\boldsymbol{\pi}}_{k}^{q}
        \right)
    }{
        \sum_{k=1}^{K}
        m_{k}^{q}
        \operatorname{sg}(r_{k}^{q})
        +\epsilon
    },
\end{equation}
where $m_{k}^{q}$ indicates valid supervision, $\operatorname{sg}(\cdot)$ denotes stop-gradient, and $\epsilon$ ensures numerical stability. The overall consistency objective is
\begin{equation}
    \mathcal{L}_{\mathrm{con}}
    =
    \mathcal{L}_{\mathrm{con}}^{s}
    +
    \mathcal{L}_{\mathrm{con}}^{p}.
\end{equation}

The normalized weighting prioritizes relatively reliable evidence in semantic alignment while stabilizing the consistency-loss scale. 
Both the evidence-side distributions and reliability scores are detached, and $\overline{\mathcal{P}}_{r}$ remains frozen; therefore, the consistency gradients act only on the report-generation pathway.

\subsection{Training Objectives and Inference}
\label{sec:training}

The generator-side modules are jointly optimized using the report-generation objective, auxiliary evidence supervision, and evidence-report consistency:
\begin{equation}
    \mathcal{L}_{\mathrm{G}}
    =
    \mathcal{L}_{\mathrm{LM}}
    +
    \lambda_{\mathrm{evi}}\mathcal{L}_{\mathrm{evi}}
    +
    \lambda_{\mathrm{con}}\mathcal{L}_{\mathrm{con}},
\end{equation}
where $\mathcal{L}_{\mathrm{LM}}$ is the autoregressive negative log-likelihood of the target current report, and $\mathcal{L}_{\mathrm{evi}}$ denotes the auxiliary evidence-supervision loss, consisting of class-balanced cross-entropy losses for disease-state and disease-progression prediction. The progression loss is computed only over valid disease labels using the progression mask.

The trainable report parser is optimized separately with
\begin{equation}
    \mathcal{L}_{\mathrm{P}}
    =
    \frac{1}{2}
    \left(
        \mathcal{L}_{\mathrm{parse}}^{s}
        +
        \mathcal{L}_{\mathrm{parse}}^{p}
    \right),
\end{equation}
where the report hidden representations are detached so that $\mathcal{L}_{\mathrm{P}}$ updates only the parser. Its frozen exponential-moving-average copy is subsequently used in $\mathcal{L}_{\mathrm{con}}$, yielding disjoint gradient paths for parser calibration and report generation.

At inference, RACE requires only the current image, previous image, and previous report. The report parser, progression annotations, and consistency branch are removed, while the evidence extraction modules, reliability-conditioned clinical prefix construction, and the LLM are retained to generate the current report autoregressively.

\section{Experiments}

\subsection{Experimental Setup}
\label{sec:experimental_setup}

\noindent \textbf{Dataset and Evaluation.}
We evaluate RACE on Longitudinal-MIMIC following the standard patient-disjoint split~\cite{zhu2023utilizing}, with 92,374 training, 737 validation, and 2,058 test samples. Each sample contains the current image, the preceding image and report, and the target current report. Disease-state supervision follows PromptMRG~\cite{jin2024promptmrg}, covering 18 conditions with four states. Since explicit progression labels are unavailable, we construct five categories: \textit{stable}, \textit{improved}, \textit{worsened}, \textit{new}, and \textit{resolved}. We report BLEU~\cite{papineni2002bleu}, METEOR~\cite{denkowski2011meteor}, ROUGE-L~\cite{lin2004rouge}, and CheXbert-based clinical efficacy~\cite{smit2020chexbert}. Mechanism-specific analyses additionally use Disease-State Macro-F1, class-wise Disease-Progression F1, Historical Carryover Error, reliability quintiles, and risk-coverage curves.

\noindent \textbf{Implementation Details.}
RACE uses frozen RAD-DINO~\cite{perezgarcia2025exploring} and BiomedVLP-CXR-BERT~\cite{boecking2022making} encoders, together with Qwen2.5-7B-Instruct~\cite{qwen2024qwen25} adapted by LoRA~\cite{hu2022lora}.
Models are trained for five epochs using BF16, a batch size of 1, gradient accumulation of 8, $\lambda_{\mathrm{evi}}=0.25$, and $\lambda_{\mathrm{con}}=0.05$. Additional details are provided in the supplementary material.

\subsection{Comparison with State-of-the-Art Methods}
\label{sec:sota}

Table~\ref{sota} compares RACE with representative single-examination and longitudinal RRG approaches, including CvT2DistilGPT2~\cite{nicolson2023improving}, R2GenGPT~\cite{wang2023r2gengpt}, PromptMRG~\cite{jin2024promptmrg}, Prefilling~\cite{zhu2023utilizing}, HERGen~\cite{wang2024hergen}, HC-LLM~\cite{liu2024hc}, MARE~\cite{gao2026mare}, and BiOTPrompt~\cite{liu2026biotprompt}. All methods are evaluated on Longitudinal-MIMIC, with CE results reported under the example-based protocol. RACE achieves the best clinical efficacy while maintaining competitive language-generation performance. Compared with BiOTPrompt, the strongest prior method in CE-F1, RACE improves Precision, Recall, and F1 by 0.9, 2.1, and 1.4 percentage points, respectively. Although MARE obtains higher lexical-overlap scores, RACE improves Precision and F1 by 4.7 and 5.6 percentage points, respectively, demonstrating that reliability-aware clinical evidence collaboration enhances diagnostic faithfulness rather than merely matching the surface wording of reference reports.

\begin{table}[t]
\centering
\small
\setlength{\tabcolsep}{5pt}
\renewcommand{\arraystretch}{0.92}
\begin{tabular}{@{}lcccc@{}}
\toprule
\textbf{Variant} & \textbf{B-4$\uparrow$} & \textbf{CE-P$\uparrow$} & \textbf{S-F1$\uparrow$} & \textbf{HCE$\downarrow$} \\
\midrule
\multicolumn{5}{@{}l}{\textit{Clinical interface}} \\
Cls.-to-Text Prompt
& 0.109 & 0.568 & 0.498 & 0.382 \\
+ Raw Visual Prefix
& 0.119 & 0.577 & 0.498 & 0.369 \\
Simple Concatenation
& 0.115 & 0.579 & 0.496 & 0.368 \\
\midrule
\multicolumn{5}{@{}l}{\textit{Clinical evidence}} \\
w/o State Evidence
& 0.115 & 0.564 & 0.199 & 0.394 \\
w/o Progression Evidence
& 0.117 & 0.584 & 0.506 & 0.387 \\
\midrule
\multicolumn{5}{@{}l}{\textit{Reliability control}} \\
w/o Prefix Reliability
& 0.120 & 0.591 & 0.510 & 0.365 \\
w/o Evidence-Report Cons.
& 0.115 & 0.573 & 0.501 & 0.390 \\
w/o Dual-Sided Reliability
& 0.119 & 0.582 & 0.499 & 0.387 \\
\midrule
\textbf{RACE}
& \textbf{0.123}
& \textbf{0.601}
& \textbf{0.535}
& \textbf{0.363} \\
\bottomrule
\end{tabular}
\caption{Ablation study of clinical evidence collaboration and reliability control. A compact set of mechanism-oriented metrics is reported. B-4 denotes BLEU-4, CE-P denotes CE Micro-P, S-F1 denotes State Macro-F1, and HCE denotes Historical Carryover Error.}
\label{tab:core_ablation}
\end{table}

\begin{figure}[t]
\centering
\includegraphics[width=\columnwidth]{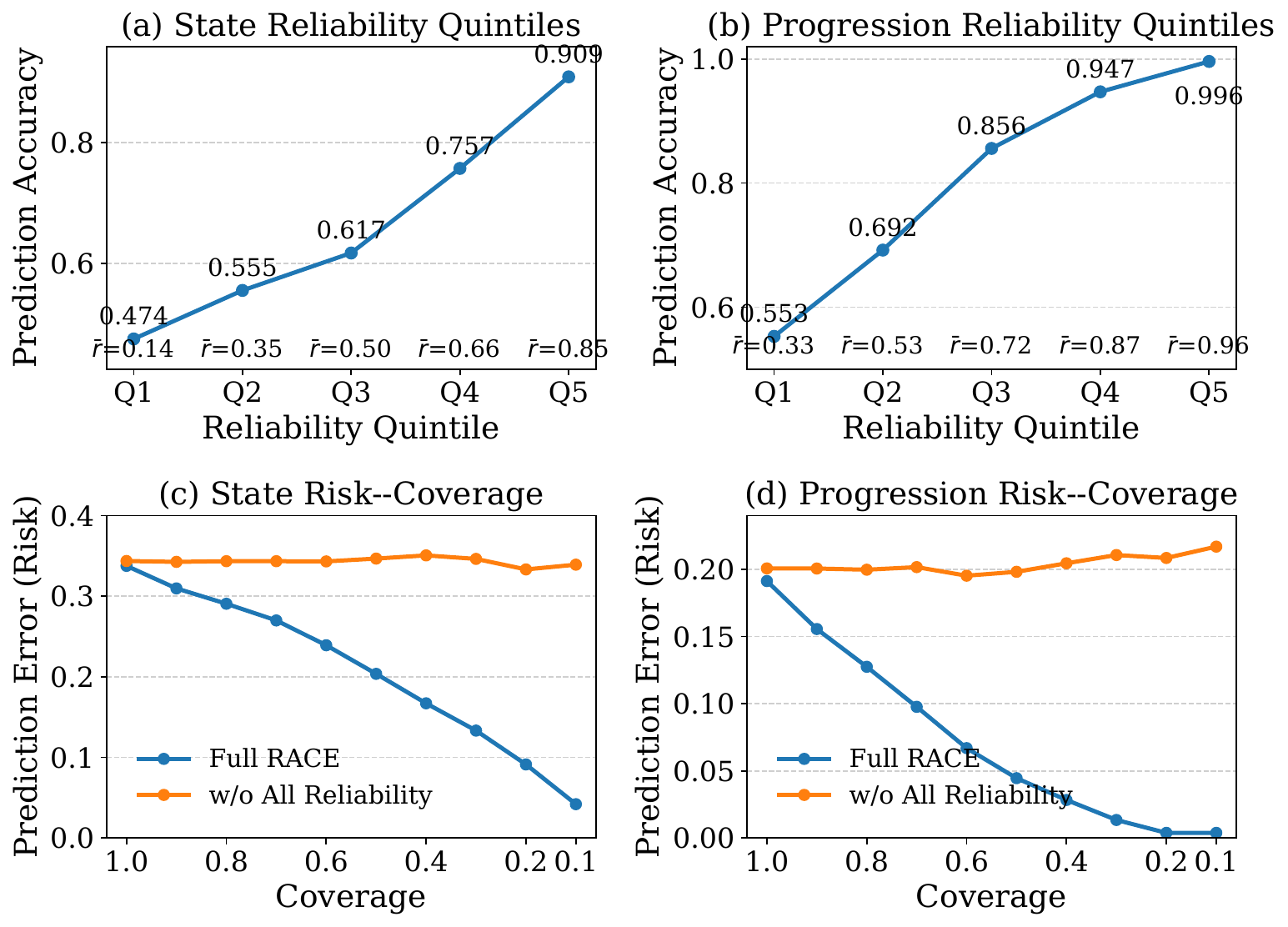}
\caption{Reliability analysis of disease-state and disease-progression evidence. Top: prediction accuracy across five equally sized reliability quintiles, ordered from the lowest (Q1) to the highest (Q5) reliability. Bottom: risk-coverage curves obtained by progressively retaining higher-reliability evidence.}
\label{fig:reliability_analysis}
\end{figure}

\begin{figure}[!tb]
\centering
\includegraphics[width=0.8\columnwidth]{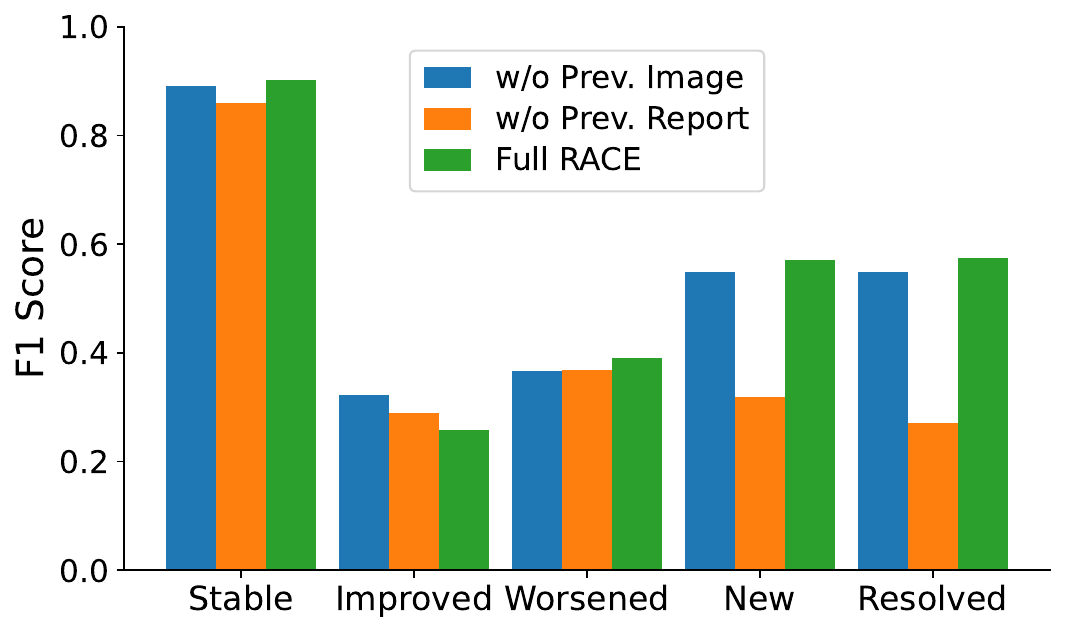}
\caption{Class-wise F1 scores for the five disease-progression categories. We compare Full RACE with variants that remove the previous image or the previous-report encoder to assess the contributions of complementary longitudinal inputs.}
\label{fig:progression_analysis}
\end{figure}

\begin{figure*}[t]
\centering
\includegraphics[width=0.98\textwidth]{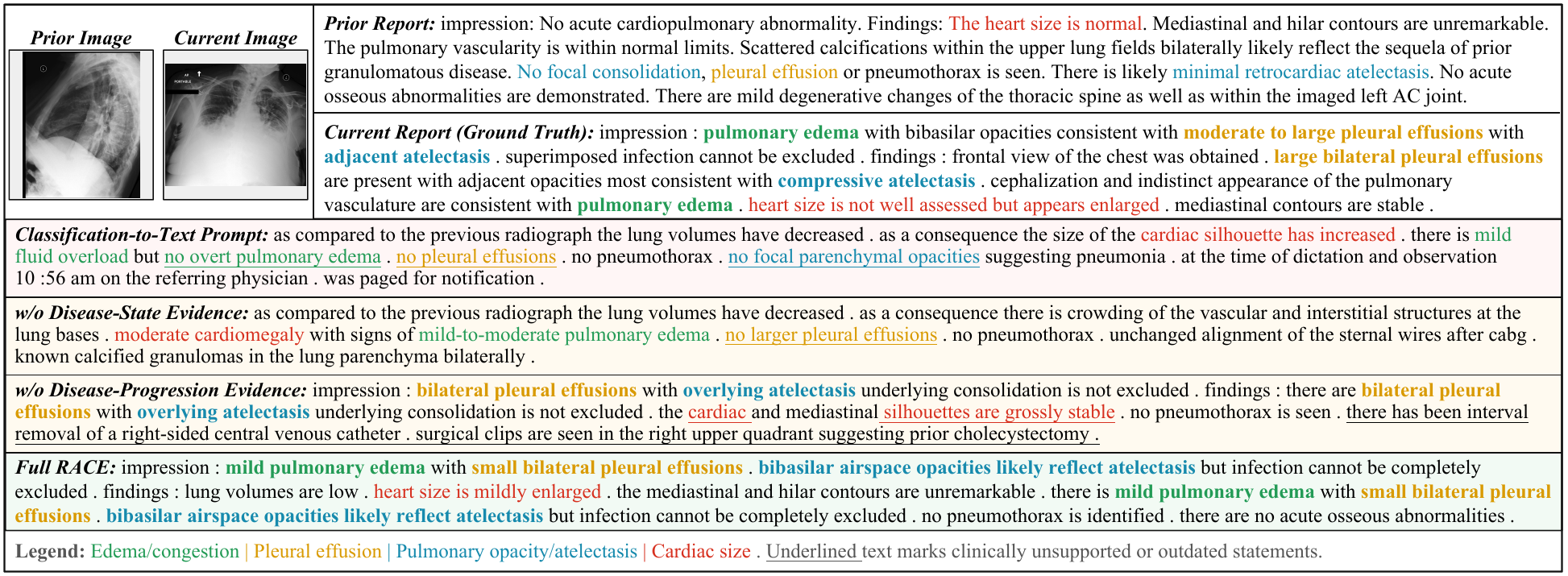}
\caption{Qualitative comparison on a longitudinal case. Colors denote different clinical concepts, while underlined text marks clinically unsupported, outdated, or severity-inaccurate statements.}
\label{fig:qualitative_case}
\end{figure*}

\subsection{Analysis of Representation-Level Clinical Evidence Collaboration}
\label{sec:analysis_evidence_collaboration}

To examine whether continuous clinical evidence provides a more effective interface than discrete diagnostic predictions, we construct two classification-to-generation baselines. The first converts the predicted disease states and progression states into textual prompts, while the second additionally provides the LLM with raw visual features. We further compare RACE with simple concatenation, which directly combines continuous state and progression representations without preserving their structured evidence semantics.

As shown in the first two blocks of Table~\ref{tab:core_ablation}, RACE outperforms both classification-to-text baselines. Although adding raw visual features partially improves generation quality, it remains inferior to RACE, indicating that raw visual context cannot fully recover the fine-grained clinical information lost through discrete predictions. RACE also surpasses simple concatenation across all reported metrics, confirming the benefit of structured disease-specific evidence. Removing Disease-State Evidence sharply reduces S-F1 to 0.199, whereas removing Disease-Progression Evidence degrades B-4, CE-P, and HCE. These results show that state evidence anchors current clinical findings, while progression evidence supports temporally consistent generation.

\subsection{Analysis of Dual-Sided Reliability Control}
\label{sec:reliability_analysis}

We analyze the two reliability mechanisms separately: reliability-conditioned evidence injection at the input side and reliability-weighted evidence-report consistency at the output side. As shown in the third block of Table~\ref{tab:core_ablation}, removing prefix reliability decreases BLEU-4, CE Precision, and State Macro-F1, indicating that suppressing uncertain evidence before generation reduces unsupported clinical content. Removing the consistency objective causes broader degradation, while eliminating both reliability mechanisms reduces clinical precision and increases historical carryover. Overall, the two mechanisms provide complementary control over evidence injection and semantic preservation.

Figure~\ref{fig:reliability_analysis} further examines whether the estimated reliability scores consistently distinguish trustworthy evidence for both disease-state and disease-progression prediction. As reliability increases from Q1 to Q5, state accuracy rises monotonically from 0.474 to 0.909, while progression accuracy increases from 0.553 to 0.996. The corresponding risk--coverage curves show that progressively retaining higher-reliability evidence substantially reduces prediction error for Full RACE, whereas the variant without reliability control exhibits nearly unchanged risk. These results demonstrate that the proposed reliability estimates provide effective rankings for both evidence streams, enabling RACE to selectively emphasize more trustworthy clinical information.

\subsection{Analysis of Progression Modeling}
\label{sec:progression_analysis}

To investigate how longitudinal inputs contribute to disease-progression modeling, Figure~\ref{fig:progression_analysis} reports the class-wise F1 scores over the five progression categories. Removing the previous report causes the largest degradation for \textit{new} and \textit{resolved}, reducing their F1 scores from 0.570 and 0.574 to 0.319 and 0.271, respectively, whereas removing the previous image produces smaller but consistent drops for \textit{worsened}, \textit{new}, and \textit{resolved}. This suggests that historical reports provide an explicit reference for whether a finding was previously present, while historical images offer complementary cues about visual changes. Across all variants, \textit{stable} is substantially easier than \textit{improved} and \textit{worsened}, since the latter require distinguishing subtle severity changes. Full RACE performs slightly worse on \textit{improved}, indicating that weak or conflicting visual changes may introduce ambiguity for fine-grained progression modeling.

\subsection{Qualitative Case Study}
\label{sec:qualitative}

Figure~\ref{fig:qualitative_case} illustrates how different clinical interfaces affect report generation. Although the ground-truth report describes pulmonary edema, bilateral pleural effusions, and bibasal atelectasis, the Classification-to-Text Prompt generates explicit negative statements for these findings. Removing Disease-State Evidence produces an incomplete description, particularly for pleural effusion and atelectasis, whereas removing Disease-Progression Evidence captures the current effusions and atelectasis but incorrectly describes the cardiac silhouette as stable. In contrast, Full RACE recovers all three major abnormalities, showing that continuous state and progression evidence provide complementary guidance beyond discrete labels. Nevertheless, it underestimates the severity of pleural effusion, indicating that fine-grained severity assessment remains challenging.

\section{Conclusions}

We presented RACE, a reliability-aware framework for longitudinal RRG that replaces discrete label prompting with representation-level clinical evidence collaboration. RACE models complementary disease-specific state and progression evidence, estimates their predictive reliability, and controls both evidence injection and evidence-report consistency. Experiments on Longitudinal-MIMIC demonstrate improved clinical efficacy while maintaining competitive language-generation quality. Further analyses show that state evidence enhances current-condition modeling, progression evidence supports temporal reasoning, and reliability estimation helps suppress unsupported clinical content. Future work will focus on finer-grained modeling of subtle progression, particularly improvement and worsening.

\section*{Acknowledgments}
This work was supported by Beijing Natural Science Foundation (4264114, L258053), China Postdoc-toral Science Foundation (2025M781451), and Capital’s Funds for Health Improvement and Research (CFH2024-2-2054).

\bibliography{aaai2027}



\clearpage
\vspace{1em}
\appendix

\renewcommand{\thesection}{Appendix~\Alph{section}}
\vspace{1em}

\vspace{1em}
\section{}\vspace{1em}
\label{app:progression_annotation}

\subsection{Disease Concepts and State Labels}

Disease-state supervision follows the annotation setting of PromptMRG~\cite{jin2024promptmrg} and covers the 18 clinical concepts listed in Table~\ref{tab:app_disease_concepts}. For each concept, the state label belongs to $\mathcal{Y}_{s}=\{\textit{not mentioned},\textit{positive},\textit{negative},\textit{uncertain}\}$. \textit{Positive} indicates that the corresponding finding is present, \textit{negative} denotes its explicit absence, and \textit{uncertain} represents an equivocal description. Importantly, \textit{not mentioned} indicates that the concept is not explicitly described and is therefore not treated as equivalent to a negative finding. These labels supervise the disease-state classifier and are not directly supplied to the report generator in RACE.

\begin{table*}[h]
\centering
\begin{tabular}{@{}clcl@{}}
\toprule
\textbf{Index} & \textbf{Clinical concept} & \textbf{Index} & \textbf{Clinical concept} \\
\midrule
1  & Enlarged Cardiomediastinum & 10 & Pleural Effusion \\
2  & Cardiomegaly               & 11 & Pleural Other \\
3  & Lung Opacity               & 12 & Fracture \\
4  & Lung Lesion                & 13 & Support Devices \\
5  & Edema                      & 14 & No Finding \\
6  & Consolidation              & 15 & Aorta Abnormal \\
7  & Pneumonia                  & 16 & Bone/Spine Abnormal \\
8  & Atelectasis                & 17 & Hemidiaphragm Abnormal \\
9  & Pneumothorax               & 18 & Lung Volume Abnormal \\
\bottomrule
\end{tabular}
\caption{The 18 clinical concepts used for disease-state and disease-progression supervision.}
\label{tab:app_disease_concepts}
\end{table*}

\subsection{Disease-Progression Label Construction}
To provide disease-level supervision for progression evidence, we construct auxiliary progression labels for each sample--disease pair by combining consecutive disease-state transitions with explicit temporal expressions extracted from the current report. The resulting label space is $\mathcal{Y}_{p}=\{\textit{stable},\textit{improved},\textit{worsened},\textit{new},\textit{resolved}\}$. Progression cues are primarily extracted from the \textit{Findings} section; diagnostically informative report content is used as a fallback when an explicit Findings section is unavailable or contains only acquisition-related descriptions.

Table~\ref{tab:app_state_transition} summarizes the transitions that can be reliably inferred from consecutive disease-state labels. A finding that remains positive or remains explicitly negative is assigned \textit{stable}. A transition from negative to positive is labeled \textit{new}, whereas a transition from positive to negative is labeled \textit{resolved}. Transitions involving \textit{not mentioned} or \textit{uncertain} are not assigned solely from categorical states because they do not provide a sufficiently reliable indication of temporal change.

\begin{table}[h]
\centering
\begin{tabular}{@{}ccc@{}}
\toprule
\textbf{Previous state} & \textbf{Current state} & \textbf{Progression} \\
\midrule
Positive & Positive & Stable \\
Negative & Negative & Stable \\
Negative & Positive & New \\
Positive & Negative & Resolved \\
Other transitions & Any & Not determined \\
\bottomrule
\end{tabular}
\caption{Disease-state transitions that provide reliable progression supervision. Other transitions require an explicit temporal expression in the current report.}
\label{tab:app_state_transition}
\end{table}

The categorical state transition alone cannot distinguish changes in severity when a finding remains present. We therefore identify explicit comparative expressions associated with each disease concept. The parser first detects temporal phrases and associates each phrase with the nearest disease mention within a local context window. Concept-specific synonyms are used to recognize alternative disease descriptions, and temporally negated expressions are discarded. Representative expressions used by the parser are summarized in Table~\ref{tab:app_temporal_cues}.

\begin{table*}[h]
\centering
\setlength{\tabcolsep}{4pt}
\begin{tabular}{@{}lp{0.84\textwidth}@{}}
\toprule
\textbf{Progression} & \textbf{Temporal expressions} \\
\midrule
Improved & partially resolved; resolving; improved; improving; improvement; decreased; decreasing; decrease; less prominent; less conspicuous; less pronounced; less extensive; less severe; smaller; reduced; diminished; partial clearing \\
Worsened & worsened; worsening; worse; increased; increasing; increase; larger; enlarging; progressed; progression; progressive; progressively; more prominent; more pronounced; more conspicuous; more extensive; more severe; interval worsening \\
New & new from prior; not previously present; not previously seen; not present on prior; not seen on prior; new; newly; interval development; developed; now seen; appeared; interval appearance \\
Resolved & almost completely resolved; completely resolved; near complete resolution; complete resolution; nearly resolved; no longer seen; disappeared; resolved; resolution; has cleared; cleared; no residual; interval resolution \\
\bottomrule
\end{tabular}
\caption{Temporal expressions used to identify explicit disease-progression descriptions in the current report. Variants are matched locally to the corresponding disease concept.}
\label{tab:app_temporal_cues}
\end{table*}

The state-transition label and explicit report cue are combined using the decision rules in Table~\ref{tab:app_progression_rules}. When only a reliable state transition is available, its corresponding label is retained. When the state transition is unavailable but one unambiguous temporal cue is detected, the explicit cue provides the label. An explicit \textit{improved} or \textit{worsened} expression may further refine an otherwise stable categorical transition, because positive-to-positive state labels do not encode changes in severity. In contrast, incompatible transition and report cues are treated as ambiguous rather than forcing a progression label.

\begin{table*}[h]
\centering
\begin{tabular}{@{}p{0.27\textwidth}p{0.28\textwidth}p{0.31\textwidth}@{}}
\toprule
\textbf{State-transition evidence} & \textbf{Explicit report evidence} & \textbf{Decision} \\
\midrule
Reliable transition & No explicit cue & Use the transition-derived label \\
No reliable transition & One unambiguous cue & Use the explicitly described label \\
Reliable transition & Same explicit label & Use the shared label \\
Stable transition & Improved or worsened cue & Use the explicit directional label \\
Reliable transition & Incompatible explicit label & Mark the pair as invalid \\
Any transition & Multiple conflicting cues & Mark the pair as invalid \\
No reliable transition & No explicit cue & Mark the pair as invalid \\
\bottomrule
\end{tabular}
\caption{Decision rules for constructing disease-progression labels from consecutive disease states and explicit temporal descriptions.}
\label{tab:app_progression_rules}
\end{table*}

\subsection{Validity Mask and Ambiguous Samples}

We associate each sample--disease pair with a binary progression-validity mask $m_{k}^{p}$. A value of $m_{k}^{p}=1$ indicates that the progression label is supported by a reliable state transition, an unambiguous explicit temporal expression, or their compatible combination. A value of $m_{k}^{p}=0$ is assigned when the required state information is missing, the transition involves \textit{not mentioned} or \textit{uncertain} without explicit temporal evidence, multiple incompatible temporal cues are detected, or the report description conflicts with the state transition.

For implementation convenience, invalid positions are stored with \textit{stable} as a placeholder label, but they are excluded from the progression classification loss and all progression-specific evaluations through the validity mask. The same principle is applied to malformed or missing disease-state annotations using a separate disease-state mask. Therefore, the placeholder value does not indicate that an invalid pair is clinically stable.

The constructed labels and masks are used only as auxiliary supervision during training and for mechanism-specific evaluation. At inference time, neither ground-truth disease states, ground-truth progression states, nor their validity masks are provided to the report generator. RACE extracts continuous state and progression evidence directly from the available images and previous report and estimates their reliability from the model's own predictive distributions.

\subsection{Label Statistics}

We follow the official patient-disjoint Longitudinal-MIMIC split~\cite{zhu2023utilizing}. Each sample contains a current chest X-ray, the immediately preceding chest X-ray, the corresponding previous report, and the current report as the generation target. The numbers of patients and examination pairs in each split are reported in Table~\ref{tab:app_dataset_statistics}.

\begin{table}[h]
\centering
\begin{tabular}{@{}lrr@{}}
\toprule
\textbf{Split} & \textbf{Patients} & \textbf{Samples} \\
\midrule
Training   & 26,156 & 92,374 \\
Validation & 203    & 737 \\
Test       & 266    & 2,058 \\
\bottomrule
\end{tabular}
\caption{Patient-disjoint data splits used in our experiments.}
\label{tab:app_dataset_statistics}
\end{table}

Progression annotations are defined at the sample--disease level rather than the examination level. Table~\ref{tab:app_progression_statistics} reports the support of the five progression categories among the 5,207 valid sample--disease pairs in the test set. Stable findings constitute the majority, while the four directional changes are considerably less frequent. We therefore report class-wise F1 rather than relying on overall accuracy alone.

\begin{table}[h]
\centering
\begin{tabular}{@{}lrr@{}}
\toprule
\textbf{Progression} & \textbf{Support} & \textbf{Proportion} \\
\midrule
Stable   & 3,859 & 74.1\% \\
Improved & 267   & 5.1\% \\
Worsened & 333   & 6.4\% \\
New      & 391   & 7.5\% \\
Resolved & 357   & 6.9\% \\
\midrule
Total    & 5,207 & 100.0\% \\
\bottomrule
\end{tabular}
\caption{Distribution of valid disease-progression labels in the test set. Support denotes the number of valid sample--disease pairs.}
\label{tab:app_progression_statistics}
\end{table}

\vspace{1em}
\section{}\vspace{1em}
\label{app:implementation_details}

\subsection{Module Configuration and Trainable Components}
\label{app:module_configuration}

The main paper describes the evidence-extraction operations and their mathematical formulation. Here, we provide the corresponding implementation specifications. Both current and previous images are processed by the same frozen RAD-DINO encoder~\cite{perezgarcia2025exploring}, while the previous report is encoded by a frozen BiomedVLP-CXR-BERT encoder~\cite{boecking2022making}.The resulting visual and textual features are mapped into a shared 768-dimensional evidence space. RACE maintains two independently optimized query banks, each containing 18 disease queries. They are initialized from the same disease-concept embeddings but do not share parameters during training.

The disease-state extractor contains two stacked eight-head cross-attention layers. The disease-progression extractor uses independently parameterized eight-head cross-attention modules for the current image, previous image, and previous report. Both the historical-text fusion gate and the current-state anchor gate are implemented as two-layer MLPs that produce one scalar weight for each disease representation and broadcast it across the feature dimension. The evidence extractors, gating modules, auxiliary classifiers, evidence projections, prefix embeddings, and report parser are trainable. The Qwen2.5-7B-Instruct backbone~\cite{qwen2024qwen25} remains frozen and is adapted using LoRA~\cite{hu2022lora}.Table~\ref{tab:app_trainable_components} summarizes the principal configurations.

\begin{table*}[h]
\centering
\small
\begin{tabular}{@{}lll@{}}
\toprule
\textbf{Component} & \textbf{Output or configuration} & \textbf{Optimization status} \\
\midrule
RAD-DINO image encoder & Current and previous image tokens & Frozen \\
BiomedVLP-CXR-BERT encoder & Previous-report tokens & Frozen \\
State disease queries & $18\times768$ & Trainable \\
Progression disease queries & $18\times768$ & Trainable \\
Disease-specific cross-attention blocks & Eight-head attention with 768-dimensional evidence & Trainable \\
Historical and anchor gates & Disease-wise scalar gates broadcast over feature dimensions & Trainable \\
State classifier & $18\times4$ logits & Trainable \\
Progression classifier & $18\times5$ logits & Trainable \\
Evidence-to-LLM projections & $768\rightarrow3584$ & Trainable \\
Disease and evidence-type embeddings & 18 disease and 2 type embeddings, each 3,584-dimensional & Trainable \\
Qwen2.5-7B-Instruct backbone & 3,584-dimensional hidden states & Frozen \\
LoRA adaptation & $r=32$, $\alpha=64$, dropout $=0.05$ & Trainable \\
Report parser & $3584\rightarrow768$ & Trainable during training only \\
EMA report parser & EMA copy of the report parser with decay $0.99$ & Frozen; updated without gradients \\
\bottomrule
\end{tabular}
\caption{Configuration and optimization status of the principal RACE components.}
\label{tab:app_trainable_components}
\end{table*}

\subsection{Clinical Prefix and Input Organization}
\label{app:prefix_organization}

The structured clinical prefix contains 36 tokens in a fixed order:
\begin{equation}
    [
    \mathbf{z}_{1}^{s},\ldots,\mathbf{z}_{18}^{s},
    \mathbf{z}_{1}^{p},\ldots,\mathbf{z}_{18}^{p}
    ].
\end{equation}
The disease order is identical to that listed in Table~\ref{tab:app_disease_concepts}. Each 768-dimensional evidence vector is projected into the 3,584-dimensional Qwen hidden space before reliability modulation and the addition of disease-identity and evidence-type embeddings.

All 18 state tokens and 18 progression tokens are retained during both training and inference. Evidence tokens are not removed according to their predicted categories or reliability scores; low-reliability evidence is attenuated through continuous scaling instead. In particular, the progression-validity mask is used only for auxiliary supervision and progression-specific evaluation. It does not determine which progression tokens are supplied to the LLM.

The 36 clinical tokens are placed before the textual context. The textual portion contains the previous report, the generation instruction, and the marker indicating the beginning of the current report. The previous report therefore contributes through two distinct paths: it is encoded by BiomedVLP-CXR-BERT for disease-progression evidence extraction and is also retained as textual historical context for the LLM. The target current report is appended only during teacher-forced training. At inference, no current-report tokens, ground-truth clinical labels, validity masks, or explicit textual reliability values are provided to the LLM. Reliability scores are estimated internally and used only to modulate the continuous evidence tokens.

\subsection{Report Parser Calibration and Gradient Routing}
\label{app:parser_optimization}

The report parser operates only on hidden states corresponding to target current-report tokens; clinical-prefix positions, previous-report tokens, instruction tokens, and padded positions are excluded. It applies disease-specific queries to the report hidden sequence and uses separate output heads to predict the four state categories and five progression categories for each disease.

We maintain a trainable report parser and a non-trainable EMA copy. The parser is first calibrated for at most 2,000 optimizer steps or one training epoch, whichever is reached first. During this warm-up stage, the report hidden states are detached so that the parser loss updates only the parser, and the consistency objective remains disabled.
After warm-up, the trainable parser continues to be optimized using detached report hidden states. Its EMA copy is updated after each parser update according to
\begin{equation}
    \bar{\boldsymbol{\theta}}
    \leftarrow
    0.99\bar{\boldsymbol{\theta}}
    +
    0.01\boldsymbol{\theta},
\end{equation}
where $\boldsymbol{\theta}$ and $\bar{\boldsymbol{\theta}}$ denote the trainable and EMA parser parameters, respectively. The frozen EMA parser then produces the report-side distributions used by the consistency objective.

The optimization paths are explicitly separated:
\begin{itemize}
    \item The parser-calibration loss updates only the trainable parser because its input report hidden states are detached.
    \item The consistency loss propagates through the report-generation pathway, including the non-detached clinical-prefix pathway.
    \item The evidence-side predictive distributions and reliability scores are detached when used as consistency targets.
    \item The EMA parser is updated only through the EMA rule and is never optimized by back-propagation.
\end{itemize}

This separation prevents direct co-adaptation between the report parser and the generator. Neither the trainable parser nor its EMA copy is retained during inference.

\subsection{Training and Inference Settings}
\label{app:training_settings}

Table~\ref{tab:app_training_settings} lists the implementation settings omitted from the main paper. All controlled baselines and ablations use the same data processing, backbone models, optimization schedule, and generation protocol unless a component is explicitly removed.

\begin{table}[h]
\centering
\setlength{\tabcolsep}{0.2pt}
\begin{tabular}{@{}ll@{}}
\toprule
\textbf{Configuration} & \textbf{Value} \\
\midrule
Input image size & $518\times518$ \\
Evidence dimension & 768 \\
LLM hidden dimension & 3,584 \\
Number of disease concepts & 18 \\
Clinical-prefix length & 36 tokens \\
Training epochs & 5 \\
Numerical precision & BF16 \\
Per-device batch size & 1 \\
Gradient accumulation & 8 \\
Effective batch size & 8 \\
Non-LLM learning rate & $1\times10^{-4}$ \\
LoRA learning rate & $5\times10^{-5}$ \\
Evidence-loss weight & 0.25 \\
Consistency-loss weight & 0.05 \\
Parser warm-up & At most 2,000 steps or one epoch \\
EMA decay & 0.99 \\
Primary random seed & 42 \\
Training hardware & One NVIDIA A800 GPU \\
\bottomrule
\end{tabular}
\caption{Training and implementation settings used for RACE.}
\label{tab:app_training_settings}
\end{table}

Checkpoint selection and decoding configurations are determined on the validation set and then fixed for test evaluation. At inference, the model retains the frozen encoders, trainable evidence-extraction modules, reliability-conditioned prefix construction, LoRA-adapted generator, and autoregressive decoding procedure. Training-only supervision branches and all ground-truth clinical annotations are removed.

\subsection{Training Algorithm}
\label{app:training_algorithm}

Algorithm~\ref{alg:race_training} summarizes the optimization procedure of RACE. We denote the generator-side parameters, including the evidence extraction modules, clinical-prefix projections, and LoRA parameters, by $\Theta_{\mathrm{G}}$. The trainable report parser and its EMA copy are parameterized by $\Theta_{\mathrm{P}}$ and $\bar{\Theta}_{\mathrm{P}}$, respectively. The parser-calibration and generator-optimization paths are explicitly separated to prevent trivial co-adaptation.

\begin{algorithm}[h]
\caption{Training procedure of RACE}
\label{alg:race_training}
\begin{algorithmic}[1]
\REQUIRE Training batch $\{\mathbf{I}_{t},\mathbf{I}_{t-1},\mathbf{R}_{t-1},\mathbf{R}_{t}\}$, state labels $\mathbf{Y}^{s}$, progression labels $\mathbf{Y}^{p}$, validity masks $\mathbf{M}^{s}$ and $\mathbf{M}^{p}$, parser warm-up length $T_{\mathrm{w}}$, and EMA decay $\beta$
\STATE Initialize $\Theta_{\mathrm{G}}$ and $\Theta_{\mathrm{P}}$, and set $\bar{\Theta}_{\mathrm{P}}\leftarrow\Theta_{\mathrm{P}}$
\FOR{each optimization step $u$}
    \STATE Encode $\mathbf{I}_{t}$, $\mathbf{I}_{t-1}$, and $\mathbf{R}_{t-1}$
    \STATE Extract disease-state evidence $\mathbf{S}$ and disease-progression evidence $\mathbf{P}$
    \STATE Predict $\boldsymbol{\Pi}^{s}$ and $\boldsymbol{\Pi}^{p}$ and compute reliabilities $\mathbf{r}^{s}$ and $\mathbf{r}^{p}$
    \STATE Compute the masked evidence-supervision loss $\mathcal{L}_{\mathrm{evi}}$
    \STATE Construct the reliability-conditioned clinical prefix $\mathbf{Z}$
    \STATE Process the target report under teacher forcing to obtain $\mathcal{L}_{\mathrm{LM}}$ and report hidden states $\mathbf{H}_{t}^{r}$
    \STATE Predict report-side distributions using $\mathcal{P}_{r}(\operatorname{sg}(\mathbf{H}_{t}^{r});\Theta_{\mathrm{P}})$
    \STATE Compute the parser-calibration loss $\mathcal{L}_{\mathrm{P}}$ and update only $\Theta_{\mathrm{P}}$
    \IF{$u\leq T_{\mathrm{w}}$}
        \STATE Set $\mathcal{L}_{\mathrm{con}}\leftarrow0$
    \ELSE
        \STATE Update $\bar{\Theta}_{\mathrm{P}}\leftarrow\beta\bar{\Theta}_{\mathrm{P}}+(1-\beta)\Theta_{\mathrm{P}}$
        \STATE Obtain report-side distributions using the frozen EMA parser $\overline{\mathcal{P}}_{r}(\mathbf{H}_{t}^{r};\bar{\Theta}_{\mathrm{P}})$
        \STATE Compute $\mathcal{L}_{\mathrm{con}}$ using detached evidence distributions and reliabilities
    \ENDIF
    \STATE Compute $\mathcal{L}_{\mathrm{G}}=\mathcal{L}_{\mathrm{LM}}+\lambda_{\mathrm{evi}}\mathcal{L}_{\mathrm{evi}}+\lambda_{\mathrm{con}}\mathcal{L}_{\mathrm{con}}$
    \STATE Update only $\Theta_{\mathrm{G}}$ using $\mathcal{L}_{\mathrm{G}}$
\ENDFOR
\ENSURE Optimized generator-side parameters $\Theta_{\mathrm{G}}$
\end{algorithmic}
\end{algorithm}

During inference, only the encoding, evidence extraction, reliability estimation, clinical-prefix construction, and autoregressive generation steps are retained. The target report, clinical annotations, validity masks, trainable report parser, EMA parser, and consistency objective are not required.

\vspace{1em}
\section{}\vspace{1em}
\label{app:interface_baselines}

\subsection{Classification-to-Text Prompt}
\label{app:classification_text_prompt}

This baseline uses the same pretrained encoders, disease-state and disease-progression extractors, auxiliary classifiers, and LoRA-adapted LLM as RACE. The primary difference lies in the clinical interface: instead of transferring continuous disease-specific evidence, it converts the predicted state and progression categories into textual guidance. The prompt template is shown below:

\begin{center}
\setlength{\fboxsep}{6pt}
\fbox{
\begin{minipage}{0.92\columnwidth}
\small\ttfamily
Previous report:\\
\{previous report\}\\[4pt]

Predicted disease states:\\
Enlarged Cardiomediastinum: \{predicted state\}.\\
Cardiomegaly: \{predicted state\}.\\
$\ldots$\\
Lung Volume Abnormal: \{predicted state\}.\\[4pt]

Predicted disease progression:\\
Enlarged Cardiomediastinum: \{predicted progression\}.\\
Cardiomegaly: \{predicted progression\}.\\
$\ldots$\\
Lung Volume Abnormal: \{predicted progression\}.\\[4pt]

Task:\\
Generate the current radiology report according to the available clinical information.\\[4pt]

Current report:
\end{minipage}
}
\end{center}

\subsection{Classification-to-Text Prompt with Raw Visual Prefix}
\label{app:classification_text_raw_visual}

This baseline uses the same textual prompt described above and additionally provides continuous current-image features to the LLM. The RAD-DINO image tokens are adaptively pooled into 32 visual tokens and projected from 768 dimensions to the 3,584-dimensional LLM hidden space. The projected visual tokens are prepended to the textual context, allowing the generator to jointly access explicit categorical predictions and fine-grained visual information.

The raw visual tokens are not restricted to predefined disease categories and therefore provide an additional pathway through which the LLM may recover information not fully represented by the discrete predictions. The previous report, auxiliary supervision, LLM backbone, and decoding protocol remain identical to those used in the preceding baseline.

\subsection{Fair Comparison Settings}
\label{app:fair_interface_comparison}

To ensure a controlled comparison, both classification-to-text baselines use the same pretrained encoders, disease-state and disease-progression supervision, LLM backbone, LoRA configuration, previous-report context, optimization schedule, and decoding settings as RACE. Their prompts are constructed exclusively from model predictions during both training and inference.

\begin{figure*}[t!]
\centering
\includegraphics[width=0.98\textwidth]{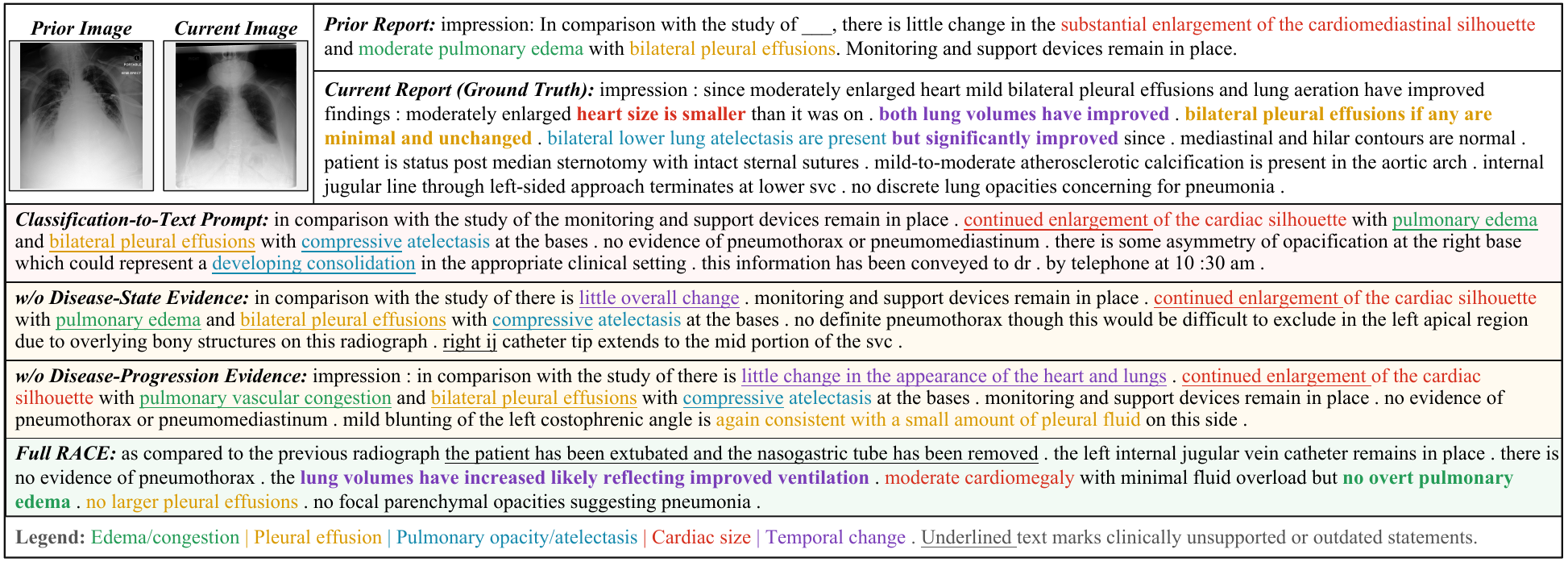}
\caption{Additional qualitative comparison on a case with longitudinal improvement. Colors denote different clinical concepts, while underlined text marks clinically unsupported or outdated statements.}
\label{fig:app_qualitative_improvement}
\end{figure*}

\vspace{1em}
\section{}\vspace{1em}
\label{app:additional_qualitative}

\subsection{Additional Qualitative Case}
\label{app:qualitative_improvement}

Figure~\ref{fig:app_qualitative_improvement} presents a case with substantial interval improvement. The previous examination documents marked cardiomediastinal enlargement, moderate pulmonary edema, and bilateral pleural effusions. In the current reference report, the cardiac silhouette becomes smaller, lung aeration improves, pleural fluid is minimal, and the bibasal atelectasis is substantially reduced. However, the Classification-to-Text Prompt retains the previous edema, effusions, and compressive atelectasis and further introduces an unsupported developing consolidation, illustrating how erroneous categorical guidance can propagate outdated or spurious findings into the generated report.

Removing Disease-State Evidence also preserves the prior abnormalities and describes only little overall change, indicating that progression cues alone are insufficient to accurately determine the current extent of residual disease. Conversely, removing Disease-Progression Evidence identifies several current findings but still describes the heart and lungs as largely unchanged and repeatedly carries forward pulmonary congestion, pleural fluid, and compressive atelectasis. This suggests that state evidence is important for reassessing the current clinical condition, while progression evidence helps determine the direction of longitudinal change.

Full RACE more accurately captures the overall improvement by describing increased lung volumes and improved ventilation, while excluding overt pulmonary edema, large pleural effusions, and focal pulmonary opacity. Some fine-grained changes, including reduced cardiac size and device-related details, are not fully aligned with the reference, leaving room for further improvement in detailed temporal reasoning.

\vspace{1em}
\section{}\vspace{1em}

\subsection{Limitations and Future Work}
Despite the consistent improvements in clinical efficacy and temporal consistency, RACE still has several limitations. First, subtle progression patterns, particularly \textit{improved} and \textit{worsened}, remain difficult to distinguish because they often involve small severity changes and potentially inconsistent visual and textual cues. Second, the rule-based progression construction provides scalable disease-level supervision but may not fully capture implicit or highly nuanced temporal descriptions. Third, the current framework considers only the immediately preceding examination and a predefined set of 18 clinical concepts, limiting its ability to model longer-term trajectories and findings outside this label space. Future work will explore longer longitudinal histories, finer-grained severity modeling, and improved progression supervision to further strengthen clinical robustness and generalizability.

\end{document}